\documentclass[10pt,twocolumn,letterpaper]{article}

\usepackage[pagenumbers]{cvpr}

\newcommand{\ours}{\textit{LAMP}}
\newcommand{\Kmax}{K_{\max}}
\newcommand{\tauf}{\tau_{f}}
\usepackage{algorithm}
\usepackage{algpseudocode}

\usepackage{capt-of} 

\usepackage{pifont}
\usepackage{xcolor}
\usepackage{colortbl}
\usepackage{makecell}
\newcommand{\cmark}{\textcolor[RGB]{46,125,50}{\ding{51}}}
\newcommand{\xmark}{\textcolor[RGB]{198,40,40}{\ding{55}}}
\definecolor{oursrow}{RGB}{237,231,246}

\usepackage{amsthm}

\usepackage{algorithm}
\usepackage{algpseudocode}

\definecolor{cvprblue}{rgb}{0.21,0.49,0.74}
\usepackage[pagebackref,breaklinks,colorlinks,allcolors=cvprblue]{hyperref}

\def\confName{CVPR}
\def\confYear{2027}

\title{LAMP: Efficient Online Video Understanding via Read-While-Write KV Cache}

\author{Rui Yang$^{1}$ \quad Wentao Zheng$^{1}$ \quad Yiran Qiao$^{1}$ \quad Jing Ma$^{1,\dagger}$\\
$^{1}$Case Western Reserve University\\
{\small $^{\dagger}$Corresponding author}
}

\begin{document}
\twocolumn[{%
\renewcommand\twocolumn[1][]{#1}%
\maketitle
\begin{center}
    \centering
    % \vspace{-22pt}
    \includegraphics[width=\textwidth]{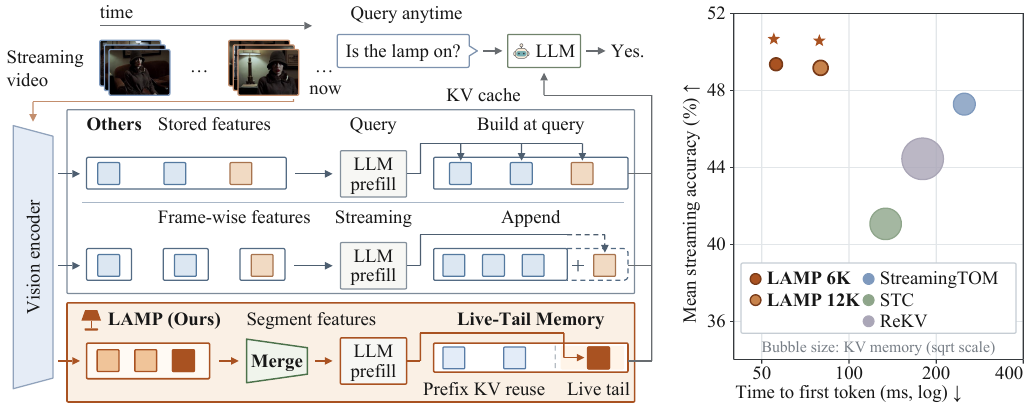}
    \vspace{5mm}
    \captionof{figure}{%
    \textbf{Overview and efficiency of \ours{}.}
    \textbf{Left:} Unlike external memories that require query-time prefill and frame-wise KV memories that append fixed-granularity representations, \ours{} maintains content-adaptive segments and updates only the segment at the cache tail.
    This enables immediate access to ongoing events while reusing historical KV entries.
    \textbf{Right:} Streaming accuracy versus time to first token (TTFT), with bubble size indicating visual KV memory.
    \ours{} answers $4.6\times$ faster than the strongest baseline with $9\times$ less KV memory.}
    \label{fig:teaser}
\end{center}
\vspace{4mm}
}]
\begin{abstract}
Streaming video understanding requires answering queries at any time as frames arrive, using only observations available so far.
An effective streaming memory should therefore balance context length, computational efficiency, and response latency.
To achieve these goals, we seek three desirable properties:
(i) \textit{adaptive merging}, which combines saliency, diversity, and memory occupancy to guide merging and extend historical context under a fixed budget;
(ii) \textit{key--value (KV) cache reuse}, which answers queries directly from the cache without re-encoding past content; and
(iii) \textit{immediate readability}, which makes newly observed content accessible to queries without waiting for additional frames.
However, combining these properties is challenging: updating cached visual representations can invalidate later cache entries that depend on them.
Existing approaches often trade off one of these properties to preserve the others.
Our key insight is to organize consecutive frames into groups and recompute only the KV entries for the newest group as new frames are added to it.
The entries for earlier groups remain unchanged and reusable, allowing queries to access newly observed content without re-encoding the visual history.
Based on this, we propose \textbf{\ours{}}, a training-free streaming memory that combines \textbf{L}ive-Tail Memory with \textbf{A}daptive \textbf{M}erging while preserving \textbf{P}refix KV reuse.
Extensive experiments show that LAMP consistently
outperforms strong training-free baselines on streaming
benchmarks. With a 6K-token budget, LAMP reduces
LLM computation by roughly 4--22$\times$ relative
to these baselines, while keeping visual KV storage
and time to first token bounded as the stream grows.
\end{abstract}

\section{Introduction}
\label{sec:intro}

Streaming video understanding requires answering questions as frames arrive, using only the observations available at query time.
For streams of unknown duration, maintaining useful visual context under a bounded memory budget becomes a key challenge.
We focus on three desirable properties for such a memory:
\textbf{adaptive merging}, which groups visually coherent consecutive frames into segments to extend temporal coverage;
\textbf{KV reuse}, which supports queries using a precomputed KV cache without re-encoding the visual history; and
\textbf{immediate readability}, which makes newly observed content accessible to queries before the segment ends.
The last property is particularly important because recent frames often provide strong evidence for streaming queries~\cite{shen2026simple}.
Can a training-free streaming memory adaptively merge frames, reuse its KV cache, and keep newly observed content readable at the same time?

Existing streaming memories can be broadly categorized by where they store visual history~\cite{zhang2026hermes}.
\emph{External memories} store captions, visual features, or tokens outside the large language model (LLM), often organizing them into events or hierarchies~\cite{xiong2025streaming,song2024moviechat,zhang2025flash,guo2026event,zeng2026streamforest,zheng2025videoscaffoldelasticscalevisualhierarchies,liang2026oasisondemandhierarchicalevent}.
These representations can be reorganized and supplemented with the latest frames, but answering a query typically requires processing the assembled memory through the LLM, incurring query-time prefill.
\emph{KV-cache memories} instead encode visual content before queries arrive and reuse the cached entries.
Existing designs typically store individual frames or fixed-length chunks~\cite{di2025streamingvideoquestionansweringincontext,yang2026streamagentanticipatoryagentsstreaming,Ning_2026,kim2025infinipotvmemoryconstrainedkvcache,yang2025streammemqueryagnostickvcache,zhang2026hermes,chen2026streamingtomstreamingtokencompression,wang2026acceleratingstreamingvideolarge}, or encode semantic segments only after detecting their boundaries~\cite{chen2025streamkvstreamingvideoquestionanswering}.
These choices lead to different trade-offs among the three properties (\cref{tab:properties}):
external memories typically incur query-time prefill, frame-based and chunk-based memories rely on predefined temporal units, and boundary-triggered encoding delays access to a segment until it ends.

A natural solution is to maintain content-adaptive segments directly in a reusable KV cache.
Unlike offline processing, where segments can be formed before encoding, streaming segmentation must accommodate new frames while queries can arrive before the current segment is complete.
Keeping this segment readable requires encoding it before it ends and revising its cached representation as it grows.
Such revisions must respect the cache's causal dependencies: later segments are encoded using earlier segments as context, so revising an earlier segment can make later cached entries inconsistent with the updated context.
Straightforward alternatives introduce other trade-offs:
encoding the unfinished segment at each query adds query-time computation;
closing it when a query arrives makes segment boundaries depend on query timing; and
merging at arbitrary cache positions requires recomputing subsequent entries or accepting an approximation.

Our key insight is to form segments in temporal order and freeze each segment when the next one begins.
Only the newest segment continues to receive frames, so recomputation can be confined to its KV entries at the cache tail.
The cached representations of earlier segments remain unchanged and reusable.
This keeps the newest segment readable throughout its formation without re-encoding the visual history.
Under this design, frozen segments are not merged again.
Merging decisions must therefore balance temporal detail and historical coverage without knowing the eventual stream length.

Based on this insight, we propose \ours{}, a training-free streaming memory that preserves prefix KV reuse through two components (\cref{fig:teaser}):

\textbf{Live-Tail Memory} stores each segment as a fixed-size token group and keeps the newest segment at the cache tail.
Each incoming frame is compressed and compared with the last frame of the current segment to decide whether it joins that segment or starts a new one.
When the current segment grows, we update its token representation and replace only its KV entries.
A bounded window of recent frame representations and a fixed-size summary of older ones prevent the representation-update cost from growing with segment length.
The previous segment is frozen when a new one begins, and the oldest segment is evicted when the memory budget is exceeded.
Queries can read both frozen segments and the current segment directly from the cache, without repeating visual prefill.

\textbf{Adaptive Merging} uses saliency and diversity to guide which visual information is retained during merging, while memory occupancy controls how aggressively frames are grouped.
With an unknown stream length, an aggressive fixed similarity threshold can discard temporal detail while memory is still available, whereas a conservative one can fill the budget early and trigger premature eviction.
We instead adjust the threshold for joining the current segment based on memory occupancy.
At low occupancy, the threshold stays close to one, favoring separate representations for individual frames.
As the memory fills, the threshold decreases toward a fixed target, allowing more aggressive merging.
Once the memory is full, the threshold remains at that target.
This policy uses available capacity to retain finer temporal detail without requiring the video length in advance.

Our contributions are summarized as follows:
\begin{itemize}
    \item We identify causal KV dependencies as a key obstacle to combining adaptive merging, KV reuse, and immediate readability, and formulate a live-tail principle: update only the newest segment while keeping earlier cached representations unchanged and reusable.

    \item We introduce \ours{}, a training-free streaming memory that keeps newly observed content readable while reusing cached visual history within a fixed memory budget.

    \item We propose adaptive merging that uses saliency and diversity to guide content retention and memory occupancy to control merging strength, balancing temporal detail and memory use without knowing the stream length.
\item Extensive experiments show that LAMP consistently
outperforms strong training-free baselines on streaming
benchmarks. With a 6K-token budget, it reduces LLM
computation by roughly 4--22$\times$ while keeping
visual KV storage and time to first token (TTFT)
bounded as the stream grows.
\end{itemize}

\section{Related Work}
\label{sec:related_work}

\paragraph{Streaming video understanding.}
Streaming video LLMs answer queries as frames arrive, using only the observations available at query time~\cite{lin2024streamingbenchassessinggapmllms, huang2025onlinevideounderstandingovbench, yang2025svbenchbenchmarktemporalmultiturn, xun2026rtvbenchbenchmarkingmllmcontinuous, lin2025ostbenchevaluatingcapabilitiesmllms}.
Training-based approaches introduce mechanisms such as step-wise LLM inference~\cite{chen2024videollmonlineonlinevideolarge}, decoupled perception and response generation~\cite{qian2025dispiderenablingvideollms}, and visual token filtering~\cite{yao2025timechatonline80visualtokens}, as well as memory-driven streaming interaction
~\cite{wang2025streambridgeturningofflinevideo,
wang2026thinkwatchingonlinestreaming,
zeng2026onestreamerunifyingperceptionmemory}. 
Training-free approaches instead adapt pretrained video LLMs to streaming inference without additional training.
Analysis of streaming benchmarks shows that recent frames alone can provide a strong baseline~\cite{shen2026simple}, highlighting the importance of keeping the latest content accessible.
Following~\cite{zhang2026hermes}, we categorize memory-based approaches into external memories and KV-cache memories according to where visual history is stored.

\paragraph{External memories.}
External memories store captions, visual features, or tokens outside the LLM and prefill a retrieved or aggregated subset when a query arrives~\cite{xiong2025streaming, qian2024streaminglongvideounderstanding, wang2025videollamblongstreamingvideo, chatterjee2025memoryefficientstreamingvideollmsrealtime}.
Memory-augmented models consolidate visual features into compact memory banks~\cite{song2024moviechat,he2024malmmmemoryaugmentedlargemultimodal}, while Flash-VStream learns a memory mechanism for real-time understanding~\cite{zhang2025flash}.
Event-based approaches further organize the stream by content.
Event-VStream uses motion, semantic, and predictive cues to detect boundaries and form compact event representations~\cite{guo2026event}.
StreamForest, VideoScaffold, and OASIS build hierarchical or adaptive memory structures for query-time retrieval or aggregation~\cite{zeng2026streamforest,zheng2025videoscaffoldelasticscalevisualhierarchies,liang2026oasisondemandhierarchicalevent, xie2026fluxmemadaptivehierarchicalmemory, wen2026eventmemagenthierarchicaleventcentricmemory, fu2026streamflowdynamicmemoryflows}.
These representations can be reorganized without updating a persistent LLM KV cache, but the assembled context still requires LLM prefill at query time.
\ours{} instead stores content-adaptive segments directly in the KV cache, allowing queries to reuse their cached entries without repeating visual prefill.

\begin{table}[!h]
\centering
\caption{\textbf{Properties of streaming memory methods.}}
\label{tab:properties}
\small
\setlength{\tabcolsep}{5.3pt}
\begin{tabular}{lccc}
\toprule
Method & \makecell{Adaptive\\merging} & \makecell{KV\\reuse} & \makecell{Immediate\\readability} \\
\midrule
MovieChat, Flash-VStream & \cmark & \xmark & \cmark \\
ReKV, StreamingTOM, STC & \xmark & \cmark & \cmark \\
StreamKV & \cmark & \cmark & \xmark \\
\rowcolor{oursrow}\textbf{\ours{} (ours)} & \cmark & \cmark & \cmark \\
\bottomrule
\end{tabular}
\vspace{-3mm}
\end{table}

\paragraph{KV-cache memories.}
KV-cache memories encode visual content before queries arrive and reuse the resulting keys and values across queries~\cite{li2025videoscanenablingefficientstreaming, xu2026streamingvlmrealtimeunderstandinginfinite, patel2025cacheflowcompressivestreamingmemory, kim2025vrexrealtimestreamingvideo}.
Frame- and chunk-based methods manage resource usage through offloading and retrieval~\cite{chen2025streamkvstreamingvideoquestionanswering,yang2026streamagentanticipatoryagentsstreaming}, clip-wise compression and retrieval~\cite{Ning_2026}, in-place compression~\cite{kim2025infinipotvmemoryconstrainedkvcache,yang2025streammemqueryagnostickvcache}, or hierarchical management and layer-wise KV
allocation~\cite{zhang2026hermes, wan2025medadynamickvcache}.
Visual token reduction has also been studied in offline video LLMs, where the full video is available~\cite{tao2025dycokedynamiccompressiontokens,shao2025holitomholistictokenmerging,huang2024prunevidvisualtokenpruning,shen2025fastviddynamicdensitypruning}.
StreamingTOM reduces incoming visual tokens before LLM encoding and retrieves quantized KV groups on demand~\cite{chen2026streamingtomstreamingtokencompression}, while STC targets visual encoding and LLM prefill efficiency~\cite{wang2026acceleratingstreamingvideolarge}; related methods also accelerate streaming video
inference through token pruning or layer skipping
~\cite{jin2025streamingassistantefficientvisualtoken,
wu2024videollmmodefficientvideolanguagestreaming}.
MuKV combines multi-grained KV compression with semi-hierarchical retrieval~\cite{xiao2026mukvmultigrainedkvcache}.
StreamKV uses semantic segmentation to organize KV compression and retrieval, but encodes a segment only after its boundary is detected~\cite{chen2025streamkvstreamingvideoquestionanswering}.
DSCache maintains a separate on-demand instant cache alongside the historical cache~\cite{pang2026decouplecachekvcache}, while FrameBlend selectively recomputes cached video tokens at query time~\cite{lee2026cachelocallyrecomputeselectively}, other designs explore historical retrieval or
parallel reasoning~\cite{
zhang2026weavetimestreamearlierframes,
zhang2026thinkasyouseestreamingchainofthoughtreasoning}.
\ours{} instead keeps content-adaptive segments in a single KV cache and updates only the segment at its tail: new frames either revise the latest segment or start a new one, while completed segments remain unchanged.
Queries therefore read the latest and the historical segments from the same cache, without a second cache or query-time re-encoding (\cref{sec:read}).
\cref{tab:properties} summarizes how representative methods differ in the three properties.

\section{Method}
\label{sec:method}

\begin{figure*}[t]
    \centering
    \includegraphics[width=\textwidth]{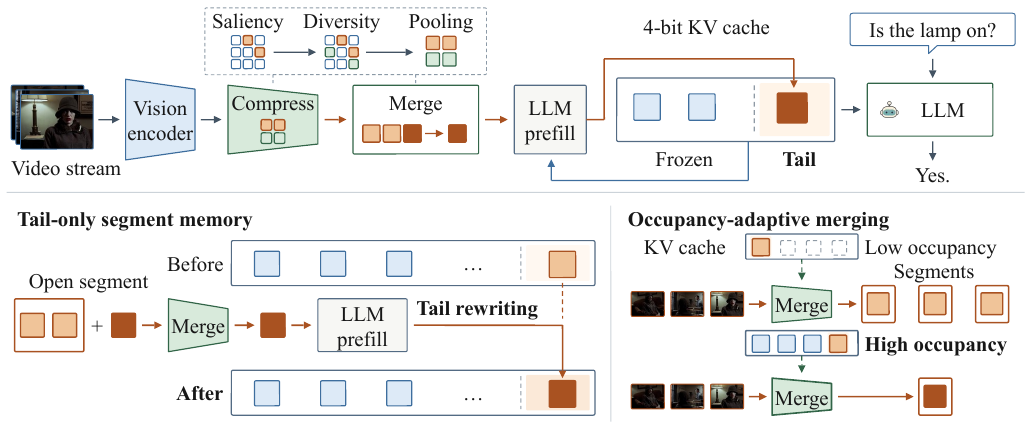}
    \caption{\textbf{Overview of \ours{}.}
    Each sampled frame is compressed into $G$ tokens and either joins the open segment at the KV cache tail or starts a new one.
    Adaptive Merging uses saliency and diversity to select representative content and adjusts the frame-grouping threshold toward $\tauf$ as memory fills.
    Only the open segment is rewritten as it grows; completed segments remain frozen and reusable, and the oldest segment is evicted when the budget is exceeded.
    Queries read both frozen segments and the latest version of the open segment.}
    \label{fig:method}
\end{figure*}

\cref{fig:method} provides an overview of \ours{}.
We first describe the streaming setting and the cache dependencies that motivate confining updates to the cache tail (\cref{sec:prelim}).
We then introduce Live-Tail Memory and Adaptive Merging for writing incoming frames (\cref{sec:write}), followed by query-time reading (\cref{sec:read}).

\subsection{Preliminaries}
\label{sec:prelim}

\paragraph{Streaming question answering.}
Consider a video stream of sampled frames $v_1, v_2, \ldots$.
A query $q$ arriving after frame $v_t$ must be answered using only $v_1, \ldots, v_t$.
A video LLM encodes each frame $v_t$ into $N$ visual tokens $X_t \in \mathbb{R}^{N \times D}$, where $D$ denotes the token dimension.
We organize consecutive frames with similar visual content into \emph{segments}, each represented by a \emph{group} of $G$ tokens.
We refer to the cached keys and values of each group as its \emph{entries}.
The memory maintains at most $\Kmax$ segments, including the newest one, so its visual KV cache stores entries for at most $\Kmax G$ tokens per layer.

\paragraph{Causal dependencies in the KV cache.}
Let $g_0$ denote a fixed system prompt and $g_1, \ldots, g_k$ the visual groups of the $k$ retained segments ($k \le \Kmax$) in temporal order.
Let $c_i$ denote the entries of $g_i$ across all LLM layers, with $c_0$ corresponding to the system prompt.
When a new or updated group $g_i$ is prefilled, its entries are computed as
\begin{equation}
    c_i = F\bigl(g_i;\, c_{<i}, p_i\bigr),
    \label{eq:causal}
\end{equation}
where $F$ denotes the LLM forward computation that returns the entries of $g_i$, $c_{<i} = (c_0, \ldots, c_{i-1})$ is the cached prefix used in that pass, and $p_i$ specifies the token position indices of $g_i$.
Under causal self-attention, each group attends to preceding cached entries and not to future groups.
This causal dependency constrains cache updates.
Modifying an interior group $g_i$ may change the entries that a new forward pass would produce for subsequent groups $g_j$ ($j > i$).
Matching a forward pass through the updated group and its successors therefore requires recomputing the affected suffix.
In contrast, updating the newest group $g_k$ requires recomputing only $c_k$, provided the preceding cache and its position indices remain unchanged.
When adding a segment exceeds the memory budget, we remove the entries of the oldest visual group $g_1$, while retaining $c_0$ and the remaining visual entries, following common practice in bounded KV caches~\cite{xiao2024efficientstreaminglanguagemodels}.
The surviving entries are reused as computed, rather than re-encoded under the shortened context.

\paragraph{Design principle.}
These observations motivate a simple rule for reconciling adaptive merging, KV reuse, and immediate readability (\cref{sec:intro}): \emph{only the newest segment may be updated, while all completed segments remain frozen until evicted}.
Restricting updates to the cache tail keeps the in-progress segment readable while allowing the preceding entries to be reused.

\subsection{Writing the Memory}
\label{sec:write}

\ours{} maintains a sequence of compressed segments in the KV cache without modifying frozen history.
Each segment goes through three states (\cref{fig:method}).
The newest segment is \emph{open}, \ie, still in progress: it absorbs incoming frames, and its group occupies the tail of the cache.
When a new segment begins, the previous one becomes \emph{frozen}, and its group is never updated again.
When the number of segments exceeds the budget $\Kmax$, the oldest segment is \emph{evicted}.
Two components carry out writing: Live-Tail Memory manages segment updates and cache reuse, while Adaptive Merging guides token aggregation and temporal grouping.

\paragraph{Live-Tail Memory.}
This component realizes the design principle as follows.
\textit{Frame representation.}
For each incoming frame $v_t$, we compress its $N$ visual tokens $X_t$ (\cref{sec:prelim}) into $G$ tokens,
\begin{equation}
  S_t = \Psi(X_t, a_t) \in \mathbb{R}^{G \times D},
  \label{eq:compress}
\end{equation}
where $a_t \in \mathbb{R}^{N}$ are attention-based saliency scores of the $N$ tokens, which the vision encoder provides at no extra cost~\cite{chen2026streamingtomstreamingtokencompression}.
The compressor $\Psi$ first selects the $G/2$ most salient tokens as centers and then repeatedly adds the token least similar to the selected centers, with a small bonus for saliency, until $G$ centers are chosen; this retains both salient and distinctive content.
Each input token is assigned to its most similar center, and each output token is the saliency-weighted average of its assigned tokens, together with their weighted average saliency.
Other per-frame compressors that output tokens with scores can replace $\Psi$.
To decide which frames to merge, we summarize each frame by a \emph{signature}, a unit vector used only for similarity comparison:
\begin{equation}
  \sigma_t = \mathrm{norm}\Bigl(\sum_{j=1}^{N} (\tilde{a}_{t,j} + \epsilon)\, \mathrm{norm}\bigl(\phi(x_{t,j})\bigr)\Bigr),
  \label{eq:signature}
\end{equation}
where $x_{t,j} \in \mathbb{R}^{D}$ is the $j$-th token of $X_t$, $\tilde{a}_{t,j}$ is its saliency score min-max rescaled to $[0, 1]$ within the frame, $\epsilon > 0$ keeps every token weight positive, $\phi(\cdot)$ selects $d$ approximately evenly spaced feature channels ($d \le D$) to reduce cost, and $\mathrm{norm}(\cdot)$ denotes $\ell_2$ normalization.
The inner normalization lets each token contribute by the direction of its features rather than their highly variable magnitude, and the outer normalization gives signatures unit length, so that their inner product is the cosine similarity and a single threshold applies to all frames.

\textit{Segment growth.}
Let $e_k$ be the open segment and $\sigma_{\mathrm{last}}$ the signature of its latest frame.
The incoming frame $v_t$ joins $e_k$ if
\begin{equation}
  \langle \sigma_t, \sigma_{\mathrm{last}} \rangle \ge \tau(k),
  \label{eq:join}
\end{equation}
where $\tau(k)$ is the similarity threshold set by Adaptive Merging according to memory occupancy (\cref{eq:threshold}).
Otherwise, $e_k$ is frozen, and $v_t$ opens a new segment $e_{k+1}$.
Segment boundaries are thus determined by adjacent-frame similarity and memory occupancy, not by when queries arrive; a query never closes the open segment.

\textit{Tail rewriting.}
Each time the open segment absorbs a frame, we rebuild its group and replace its entries at the tail of the cache.
A segment may span any number of frames.
To bound the cost of rebuilding, it keeps the compressed tokens of only its latest $L$ frames, called its \emph{window}, and folds older frames into a \emph{prefix summary} $P$ of at most $G$ tokens, which is initially empty.
Keeping a window lets recent frames contribute their per-frame compressed features directly to each rebuild, rather than only through the repeatedly compressed prefix summary.
When a frame $S_{t'}$ leaves the window, the summary is updated as $P \gets \Psi([P; S_{t'}])$, where $[\cdot\,;\cdot]$ concatenates tokens; saliency scores are propagated through each compression step.
The group of the open segment is then
\begin{equation}
  g_k = \Psi\bigl([P;\, S_{j_1};\, \ldots;\, S_{j_m}]\bigr),
  \label{eq:group}
\end{equation}
where $j_1 < \cdots < j_m$ index the $m \le L$ frames in the window; the scores carried by $\Psi$ are omitted for brevity.
Because $P$ holds at most $G$ tokens and the window at most $L$ frames, updating the summary processes at most $2G$ tokens and rebuilding the group at most $(L+1)G$ tokens, regardless of how long the segment lasts.
We then remove the previous entries of the open segment
from the tail. For tail prefill, the retained prefix
is mapped to contiguous positions through RoPE
correction without modifying its stored KV entries.
We assign $p_k$ immediately after this prefix and
compute $c_k = F(g_k; c_{<k}, p_k)$.
No subsequent group depends on the removed version, and queries are never written back (\cref{sec:read}), so no other entry needs to be recomputed.
Each rewrite prefills only $G$ new tokens while attending to the retained prefix, without recomputing existing entries.
The number of newly prefilled tokens is independent of memory size and the number of past queries.

\paragraph{Live-tail equivalence.}
Given the same frozen prefix, position indices, and deterministic inference, the last recomputation of the cache tail produces the same KV entries as encoding the segment's final group once after the segment ends.
Both computations apply $F$ to the same final group, prefix, and positions, and neither uses intermediate group versions.
The frozen prefix remains unchanged while a segment is in progress, since segments are added or evicted only when a new segment begins.
Hence, under identical segmentation, eviction, and position assignment, Live-Tail Memory stores exactly the same frozen segments as delayed encoding, while keeping the in-progress segment immediately readable by queries.
This design also provides a clear separation between cache updates and historical context reuse.
Once a frame group is finalized, its cached representations can be directly reused for subsequent
queries without further recomputation.
As a result, new observations can be incorporated incrementally without re-encoding the accumulated
visual history.

\paragraph{Adaptive Merging.}
Adaptive Merging determines both which visual information to retain and whether an incoming frame joins the open segment.
For content retention, the compressor $\Psi$ selects representative centers using saliency and feature diversity, then merges assigned tokens through saliency-weighted averaging (\cref{eq:compress}).
The same compressor aggregates tokens across frames when rebuilding the open segment (\cref{eq:group}), consolidating redundant content while prioritizing salient and distinctive features.
For temporal grouping, frame signatures measure similarity (\cref{eq:signature,eq:join}), while memory occupancy controls the threshold for joining the open segment.

Since frozen segments are never merged again, temporal grouping must balance detail and historical coverage without knowing how long the stream will last.
A low fixed threshold can merge similar frames while much of the budget remains unused, whereas a high threshold can create many segments and trigger early eviction.
We instead let the threshold depend on the \emph{occupancy} $k / \Kmax$, the fraction of the budget in use:
\begin{equation}
  \tau(k) = 1 - (1 - \tauf)
  \min\Bigl(1, \frac{k}{\Kmax}\Bigr)^{\gamma},
  \label{eq:threshold}
\end{equation}
where $k$ is the number of segments before the incoming frame is processed, $\tauf \in (0, 1)$ is the threshold once the memory is full, and $\gamma>0$ controls how quickly the threshold decreases.
Choosing $\gamma>1$ keeps the threshold close to one at low occupancy, favoring finer temporal detail.
As the memory fills, the threshold decreases toward $\tauf$, allowing similar frames to share a segment more readily.
Once the memory is full, $k$ stays at $\Kmax$ and the threshold remains at $\tauf$.
This schedule balances temporal detail and historical coverage without requiring the stream length in advance.

\subsection{Query-time Reading}
\label{sec:read}

At query time, the model reads the cached prompt and all retained visual groups, including the latest version of the open segment, without re-encoding previously observed frames.
Since the memory is bounded, the query attends to every retained group in temporal order, and no query-dependent retrieval is needed.
Because older groups may be evicted, the recorded
positions of retained keys need not be contiguous.
We construct a contiguous attention view by applying
the corresponding RoPE correction to cached keys,
while leaving values unchanged. This view is used
for both tail prefill and query answering, without
recomputing frozen KV entries. Consequently, the
logical position range is bounded by
$|g_0| + K_{\max}G + |q|$, independent of stream length.

\paragraph{Cost.}
The visual KV cache never exceeds $\Kmax G$ tokens per layer, and answering a query prefills only its $|q|$ question tokens, each attending to at most $|g_0| + \Kmax G + |q|$ entries per layer.
For a fixed query length, KV storage and query prefilling cost are therefore bounded by the memory budget rather than the amount of video.
On the writing side, each new or updated segment
prefills $G$ tokens. For efficiency, intermediate
segment versions superseded within an encoding batch
are skipped. When a query arrives, pending updates
are finalized before answering, ensuring that the
cache reflects all frames observed up to that point.

\begin{table*}[t]
\centering
\caption{Accuracy and inference efficiency with LLaVA-OneVision-7B. OVO is the equally weighted mean of its three categories (\cref{tab:online_detail}). TF/Q denotes TFLOPs per query, including visual encoding and LLM computation; KV denotes mean query-visible visual tokens. Best and second-best values among the listed configurations are shown in \textbf{bold} and \underline{underline}, respectively. 
}
\label{tab:main}
\setlength{\tabcolsep}{5pt}
\begin{tabular}{lcccccccc}
\toprule
 & \multicolumn{3}{c}{\textbf{Streaming accuracy (\%) $\uparrow$}}
 & \multicolumn{2}{c}{\textbf{Offline accuracy (\%) $\uparrow$}}
 & \multicolumn{3}{c}{\textbf{Efficiency $\downarrow$}} \\
\cmidrule(lr){2-4}\cmidrule(lr){5-6}\cmidrule(lr){7-9}
Method & RVS-Ego & RVS-Movie & OVO & VideoMME & EgoSchema
& TF/Q & KV tokens & TTFT (ms) \\
\midrule
StreamingTOM~\cite{chen2026streamingtomstreamingtokencompression} & 52.90 & 36.17 & 52.48 & \underline{58.96} & \textbf{65.40} & 17.53 & 53.1K & 254 \\
STC~\cite{wang2026acceleratingstreamingvideolarge} & 49.15 & 24.99 & 45.55 & 54.19 & 61.80 & 19.93 & 68.0K & 134 \\
ReKV~\cite{di2025streamingvideoquestionansweringincontext} & 50.99 & 29.08 & 50.12 & 55.56 & 63.40 & 51.84 & 208.2K & 181 \\
StreamKV~\cite{chen2025streamkvstreamingvideoquestionanswering} & 51.95 & 32.55 & 50.45 & 55.30 & 61.80 & 62.89 & 170.7K & 311 \\
\specialrule{\lightrulewidth}{\aboverulesep}{2pt}
\rowcolor{gray!8}
\textbf{\ours{}} (12K)\rule{0pt}{2.5ex} & \underline{53.99} & \underline{40.21} & \textbf{52.79} & \textbf{59.63} & \underline{64.80} & \underline{10.88} & \underline{11.5K} & \underline{79} \\
\rowcolor{gray!8}
\textbf{\ours{}} (6K)\rule[-1.0ex]{0pt}{0pt} & \textbf{54.20} & \textbf{40.89} & \underline{52.73} & 58.11 & 64.60 & \textbf{10.13} & \textbf{5.9K} & \textbf{55} \\
\specialrule{\heavyrulewidth}{2pt}{0pt}
\end{tabular}
\end{table*}

\section{Experiments}
\label{sec:exp}
Our evaluation addresses four research questions: \textbf{RQ1: Effectiveness.} Can \ours{} achieve strong accuracy on streaming and offline video understanding with a bounded visual memory? \textbf{RQ2: Efficiency.} How much does prefix KV reuse reduce computation, storage, and query latency? \textbf{RQ3: Adaptive memory.} How do occupancy-aware merging decisions affect temporal coverage and accuracy under a fixed budget? \textbf{RQ4: Immediate access.} How important are live-tail readability and temporal position correction for answering queries about an evolving stream?

\subsection{Experimental Setup}
\label{sec:setup}

\paragraph{Benchmarks.}
We evaluate \ours{} on both streaming and offline video understanding.
For streaming evaluation, we use RVS-Ego and RVS-Movie~\cite{zhang2025flash}, where each question must be answered using only frames observed before the query, and OVO-Bench~\cite{li2025ovobenchfarvideollmsrealworld}, which evaluates real-time perception, backward tracing, and forward responding.
For offline evaluation, we use VideoMME~\cite{fu2025videommefirstevercomprehensiveevaluation} and EgoSchema~\cite{mangalam2023egoschemadiagnosticbenchmarklongform}, and we use LongVideoBench~\cite{wu2024longvideobenchbenchmarklongcontextinterleaved} to analyze long videos of varying duration.
Together, these benchmarks cover real-time queries, temporal reasoning, and long-video understanding.

\paragraph{Baselines and protocol.}
We compare \ours{} with training-free streaming methods, including StreamingTOM~\cite{chen2026streamingtomstreamingtokencompression}, STC~\cite{wang2026acceleratingstreamingvideolarge}, ReKV~\cite{di2025streamingvideoquestionansweringincontext}, and StreamKV~\cite{chen2025streamkvstreamingvideoquestionanswering}, using LLaVA-OneVision-7B~\cite{li2024llavaonevisioneasyvisualtask} as the shared backbone.
We use matched frame sampling and other settings across methods.
Open-ended RVS answers are evaluated by gpt-oss-20b with a common judging prompt. \ours{} also ranks first under three additional judges; multiple-choice benchmarks are scored using their prescribed answer-parsing rules.
For efficiency, we report end-to-end FLOPs per query, visual KV cache size, and time to first token (TTFT). 

\paragraph{Implementation.}
By default, \ours{} stores at most 120 groups of 50 visual tokens (6K tokens), each group representing an entire segment rather than a single frame, with the visual KV entries stored in 4 bits using group-wise affine quantization~\cite{pmlr-v235-liu24bz}; we also evaluate a 12K-token variant. We use a merging threshold of $\tauf=0.98$, occupancy exponent $\gamma=4$, and a recent-frame window of $L=8$. The exponent keeps the merging threshold high while the memory has spare capacity, reserving more aggressive merging for high occupancy. The channel projection uses 128 evenly spaced feature dimensions.
Frames are sampled at 0.5 FPS, or 0.2 FPS for offline videos longer than 30 minutes, following the protocol in~\cite{chen2026streamingtomstreamingtokencompression}.
All experiments run on a single NVIDIA RTX A6000 (48 GB).
Additional implementation details are provided in the supplementary material.

\subsection{Main Results (RQ1)}
\label{sec:main_results}

\paragraph{Streaming video understanding.}
Both memory budgets outperform every baseline on all three streaming benchmarks and efficiency metrics (\cref{tab:main}).
On RVS-Movie, \ours{} (6K) achieves the highest accuracy of 40.89\%, improving over StreamingTOM by 4.72 points; it also improves RVS-Ego by 1.30 points.
Both variants outperform all baselines in every history group from four minutes onward (\cref{tab:rvs_history}).
The 12K variant leads the 4--12-minute group at 44.21\%, while 6K improves over StreamingTOM by 6.43 and 5.65 points for 12--20 and over 20 minutes, respectively.
For histories exceeding 20 minutes, the 6K variant also outperforms StreamKV and ReKV by 8.83 and 10.42 percentage points, respectively.
These results highlight strong long-history understanding within a compact 6K-token memory budget.

\begin{table}[t]
\caption{RVS-Movie accuracy (\%) by observed history length. Queries are grouped by the duration of video observed before each query (in minutes), with frames sampled at 0.5\,FPS. 
}
\label{tab:rvs_history}
\small
\begin{tabular*}{\columnwidth}{@{\extracolsep{\fill}}lccccc@{}}
\toprule
Method & 0--4 & 4--12 & 12--20 & $>$20 & All \\
\midrule
StreamingTOM & \textbf{45.45} & 39.47 & 34.54 & 32.51 & 36.17 \\
STC & 37.12 & 25.26 & 23.55 & 23.50 & 24.99 \\
ReKV & 30.30 & 32.11 & 27.32 & 27.74 & 29.08 \\
StreamKV & 41.67 & 37.02 & 29.51 & 29.33 & 32.55 \\
\midrule
\ours{} (12K) & \underline{43.94} & \textbf{44.21} & \underline{38.93} & \underline{36.75} & \underline{40.21} \\
\ours{} (6K) & \underline{43.94} & \underline{42.81} & \textbf{40.97} & \textbf{38.16} & \textbf{40.89} \\
\bottomrule
\end{tabular*}
\end{table}

\paragraph{Real-time, backward, and forward reasoning.}
\cref{tab:online_detail} shows that \ours{} (12K) leads real-time perception (61.23\%) and overall accuracy (52.79\%), while 6K leads forward responding (51.58\%).
The 6K variant improves over StreamingTOM in every category and exceeds ReKV and StreamKV in forward responding by 7.82 and 5.25 points, respectively.
These results highlight effective support for queries spanning past observations, current states, and forward responses.

\begin{table}[t]
\caption{OVO-Bench accuracy (\%) by category: backward tracing (BT), real-time perception (RT), and forward responding, with their equally weighted average. 
}
\label{tab:online_detail}
\small
\begin{tabular*}{\columnwidth}{@{\extracolsep{\fill}}lcccc@{}}
\toprule
Method & BT & RT & Forward & Overall \\
\midrule
StreamingTOM & 45.53 & 60.44 & \underline{51.48} & 52.48 \\
STC & 45.51 & 52.30 & 38.85 & 45.55 \\
ReKV & \textbf{47.01} & 59.60 & 43.76 & 50.12 \\
StreamKV & 45.40 & 59.63 & 46.33 & 50.45 \\
\midrule
\ours{} (12K) & \underline{46.02} & \textbf{61.23} & 51.13 & \textbf{52.79} \\
\ours{} (6K) & 45.71 & \underline{60.90} & \textbf{51.58} & \underline{52.73} \\
\bottomrule
\end{tabular*}
\end{table}

\paragraph{Offline video understanding.}
\ours{} also performs well when questions are asked after the video ends. On VideoMME, the 12K variant reaches 59.63\% overall accuracy, the highest among the methods in \cref{tab:main}.
Compared with the baselines in \cref{tab:main}, it ranks first on six task types and ties for first on three more, with particularly strong temporal reasoning (45.20\% vs.\ 37.85\% for StreamingTOM).
On EgoSchema, 12K reaches 64.80\%, exceeding ReKV by 1.40 points; 6K outperforms STC and StreamKV by 2.80 points.
Both memory budgets outperform STC, ReKV, and StreamKV on both offline benchmarks, demonstrating the effectiveness of \ours{} beyond streaming queries.

\begin{figure*}[t]
\centering
\includegraphics[width=\linewidth]{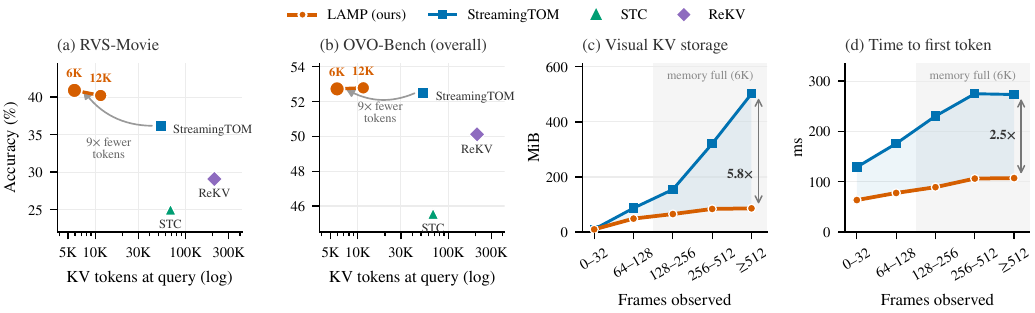}
\caption{\textbf{Accuracy--memory trade-off and scaling with stream length.}
(a,b)~Accuracy on RVS-Movie and OVO-Bench (overall) versus mean visual KV tokens at query time on held-out RVS-Ego (log scale). At 6K, \ours{} exceeds StreamingTOM on both benchmarks with $9\times$ fewer visual tokens.
(c,d)~Visual KV storage and time to first token on LongVideoBench, grouped by the number of frames observed before the query. 
At longer observed histories, LAMP's KV storage and
TTFT approach a plateau, whereas StreamingTOM's
continue to increase. At $\geq512$ frames, LAMP
stores $5.8\times$ less KV and responds
$2.5\times$ faster.
}
\vspace{4mm}
\label{fig:efficiency}
\end{figure*}

\paragraph{Computational efficiency (RQ2).}
\ours{} substantially reduces computation, memory use, and response latency.
On RVS-Ego, the 6K variant requires only 10.13 TFLOPs per query, reducing end-to-end computation by 42.2\%, 80.5\%, and 83.9\% compared with StreamingTOM, ReKV, and StreamKV, respectively.
It also uses $3.9\times$ less LLM computation than StreamingTOM (2.52 vs.\ 9.92 TFLOPs per query), up to $22\times$ less than the other baselines, and $9.0\times$ less stored visual KV memory than StreamingTOM (97 vs.\ 872\,MiB).
In a matched timing study, mean TTFT drops from 254 to 55\,ms, a $4.6\times$ speedup over StreamingTOM; relative to StreamKV, the speedup is $5.7\times$.
The 12K variant also achieves a $3.2\times$ TTFT speedup over StreamingTOM.

Prefix KV reuse retains historical entries and avoids repeating the visual prefill of previously processed content.
We examine the cost of rebuilding visual context by comparing prefix KV reuse with encoding the active segment on demand and re-encoding the full visual history.
\ours{} sustains the highest streaming throughput among the compared methods.
As the stream grows, LAMP's KV storage and TTFT
increase slowly and approach a plateau, whereas
those of StreamingTOM continue to grow (Fig.~\ref{fig:efficiency}c,d).

\subsection{Ablation Studies}
\label{sec:component}

\begin{table}[t]
\centering
\caption{LongVideoBench accuracy (\%) by video duration for variants of \ours{} with different merging strategies under the same memory budget. Frame FIFO disables merging and stores each frame as a separate group.}
\label{tab:adaptive}
\small
\setlength{\tabcolsep}{3pt}
\begin{tabular}{@{}lccccc@{}}
\toprule
Variant & 8--15\,s & 15--60\,s & 3--10\,m & 15--60\,m & All \\
\midrule
Frame FIFO & 62.43 & \textbf{69.77} & 53.16 & 44.15 & 52.80 \\
Fixed threshold & 55.56 & 65.12 & 54.61 & 46.63 & 52.73 \\
Occupancy-adaptive & \textbf{62.96} & \textbf{69.77} & \textbf{57.77} & \textbf{46.99} & \textbf{55.50} \\
\bottomrule
\end{tabular}
\end{table}

\paragraph{Occupancy-adaptive merging (RQ3).}
\cref{tab:adaptive} compares occupancy-adaptive merging with fixed-threshold merging and frame FIFO under the same memory budget.
On LongVideoBench, occupancy-adaptive merging reaches 55.50\% overall accuracy, improving over fixed-threshold merging (52.73\%) and frame FIFO (52.80\%).
It achieves the best or joint-best accuracy in every duration group, with gains of 4.61 and 2.84 points over frame FIFO for 3--10- and 15--60-minute videos, respectively.
For videos lasting 8--15 and 15--60 seconds, the gains over fixed-threshold merging are 7.40 and 4.65 percentage points, respectively.
These results support adjusting merging strength to memory occupancy to improve accuracy under a fixed budget.
We further vary the occupancy exponent $\gamma$, the recent-frame window, and the signature dimension to examine parameter sensitivity.

\paragraph{Immediate access and temporal positioning.}
The live tail keeps ongoing visual evidence immediately accessible, while query-time temporal repositioning adjusts the positions of retained keys when cached history is reused.
Together, these mechanisms allow queries to access both the unfinished segment and frozen historical segments without re-encoding the visual history.

\section{Conclusion}
\label{sec:conclusion}

We presented \ours{}, a training-free streaming memory framework for efficient video understanding.
Adaptive Merging uses saliency and diversity to guide content retention and groups visually coherent frames into compact segments.
Its merging threshold adapts to memory occupancy, balancing temporal detail and historical coverage without requiring the stream length in advance.
Live-Tail Memory keeps newly observed content accessible to queries, while prefix KV reuse avoids re-encoding the visual history.
By limiting updates to the newest segment at the cache tail, \ours{} combines these properties without modifying the cached entries of earlier segments.
Experiments demonstrate strong accuracy across streaming and offline benchmarks.
On the evaluated streaming workload, \ours{} also substantially reduces LLM computation, visual KV storage, and time to first token relative to the compared training-free baselines.
Together, these results show that a bounded streaming memory can adapt to incoming content and remain immediately readable while efficiently reusing past computation.

\paragraph{Limitations.}
Our current work focuses on efficient streaming video understanding
under a fixed memory budget.
An interesting direction for future work is to explore lightweight
long-term retrieval mechanisms that complement the active memory
and support queries involving more distant historical events.

{
    \small
    \bibliographystyle{ieeenat_fullname}
    \bibliography{main}

@String(CVPR= {IEEE Conf. Comput. Vis. Pattern Recog.})

@String(ICCV= {Int. Conf. Comput. Vis.})

@String(CVPR  = {CVPR})

@String(ICCV  = {ICCV})

@article{shen2026simple,
  title={A simple baseline for streaming video understanding},
  author={Shen, Yujiao and Tian, Shulin and Yang, Jingkang and Liu, Ziwei},
  journal={arXiv preprint arXiv:2604.02317},
  year={2026}
}

@inproceedings{zhang2026hermes,
  title={Hermes: Kv cache as hierarchical memory for efficient streaming video understanding},
  author={Zhang, Haowei and Yang, Shudong and Fu, Jinlan and Ng, See Kiong and Qiu, Xipeng},
  booktitle={Proceedings of the 64th Annual Meeting of the Association for Computational Linguistics (Volume 1: Long Papers)},
  pages={8411--8430},
  year={2026}
}

@inproceedings{xiong2025streaming,
  title={Streaming video understanding and multi-round interaction with memory-enhanced knowledge},
  author={Xiong, Haomiao and Yang, Zongxin and Yu, Jiazuo and Zhuge, Yunzhi and Zhang, Lu and Zhu, Jiawen and Lu, Huchuan},
  booktitle={International Conference on Learning Representations},
  volume={2025},
  pages={69332--69351},
  year={2025}
}

@inproceedings{song2024moviechat,
  title={Moviechat: From dense token to sparse memory for long video understanding},
  author={Song, Enxin and Chai, Wenhao and Wang, Guanhong and Zhang, Yucheng and Zhou, Haoyang and Wu, Feiyang and Chi, Haozhe and Guo, Xun and Ye, Tian and Zhang, Yanting and others},
  booktitle={2024 IEEE/CVF Conference on Computer Vision and Pattern Recognition (CVPR)},
  pages={18221--18232},
  year={2024},
  organization={IEEE}
}

@inproceedings{zhang2025flash,
  title={Flash-vstream: Efficient real-time understanding for long video streams},
  author={Zhang, Haoji and Wang, Yiqin and Tang, Yansong and Liu, Yong and Feng, Jiashi and Jin, Xiaojie},
  booktitle={2025 IEEE/CVF International Conference on Computer Vision (ICCV)},
  pages={21059--21069},
  year={2025},
  organization={IEEE}
}

@inproceedings{guo2026event,
  title={Event-VStream: Event-Driven Real-Time Understanding for Long Video Streams},
  author={Guo, Zhenghui and Man, Yuanbin and Sheng, Junyuan and Lin, Bowen and Ahmed, Ahmed and Jiang, Bo and Zhang, Boyuan and Yin, Miao and Jin, Sian and Gnawali, Omprakash and others},
  booktitle={Proceedings of the IEEE/CVF Conference on Computer Vision and Pattern Recognition},
  pages={3060--3069},
  year={2026}
}

@article{zeng2026streamforest,
  title={Streamforest: Efficient online video understanding with persistent event memory},
  author={Zeng, Xiangyu and Qiu, Kefan and Zhang, Qingyu and Li, Xinhao and Wang, Jing and Li, Jiaxin and Yan, Ziang and Tian, Kun and Tian, Meng and Zhao, Xinhai and others},
  journal={Advances in Neural Information Processing Systems},
  volume={38},
  pages={75804--75835},
  year={2026}
}

@misc{zheng2025videoscaffoldelasticscalevisualhierarchies,
      title={VideoScaffold: Elastic-Scale Visual Hierarchies for Streaming Video Understanding in MLLMs}, 
      author={Naishan Zheng and Jie Huang and Qingpei Guo and Feng Zhao},
      year={2025},
      eprint={2512.22226},
      archivePrefix={arXiv},
      primaryClass={cs.CV},
      url={https://arxiv.org/abs/2512.22226}, 
}

@misc{liang2026oasisondemandhierarchicalevent,
      title={OASIS: On-Demand Hierarchical Event Memory for Streaming Video Reasoning}, 
      author={Zhijia Liang and Jiaming Li and Weikai Chen and Yanhao Zhang and Haonan Lu and Guanbin Li},
      year={2026},
      eprint={2604.17052},
      archivePrefix={arXiv},
      primaryClass={cs.CV},
      url={https://arxiv.org/abs/2604.17052}, 
}

@misc{di2025streamingvideoquestionansweringincontext,
      title={Streaming Video Question-Answering with In-context Video KV-Cache Retrieval}, 
      author={Shangzhe Di and Zhelun Yu and Guanghao Zhang and Haoyuan Li and Tao Zhong and Hao Cheng and Bolin Li and Wanggui He and Fangxun Shu and Hao Jiang},
      year={2025},
      eprint={2503.00540},
      archivePrefix={arXiv},
      primaryClass={cs.CV},
      url={https://arxiv.org/abs/2503.00540}, 
}

@misc{yang2026streamagentanticipatoryagentsstreaming,
      title={StreamAgent: Towards Anticipatory Agents for Streaming Video Understanding}, 
      author={Haolin Yang and Feilong Tang and Lingxiao Zhao and Xinlin Zhuang and Yifan Lu and Xiang An and Ming Hu and Xiaofeng Zhang and Abdalla Swikir and Junjun He and Zongyuan Ge and Muhammad Haris Khan and Imran Razzak},
      year={2026},
      eprint={2508.01875},
      archivePrefix={arXiv},
      primaryClass={cs.CV},
      url={https://arxiv.org/abs/2508.01875}, 
}

@inproceedings{Ning_2026, series={DAC ’26},
   title={LiveVLM: Efficient Online Video Understanding via Streaming-Oriented KV Cache and Retrieval},
   url={http://dx.doi.org/10.1145/3770743.3804012},
   DOI={10.1145/3770743.3804012},
   booktitle={Proceedings of the 63rd ACM/IEEE Design Automation Conference},
   publisher={ACM},
   author={Ning, Zhenyu and Liu, Guangda and Jin, Qihao and Li, Chengwei and Ding, Wenchao and Guo, Minyi and Zhao, Jieru},
   year={2026},
   month=July, pages={1–7},
   collection={DAC ’26} }

@misc{kim2025infinipotvmemoryconstrainedkvcache,
      title={InfiniPot-V: Memory-Constrained KV Cache Compression for Streaming Video Understanding}, 
      author={Minsoo Kim and Kyuhong Shim and Jungwook Choi and Simyung Chang},
      year={2025},
      eprint={2506.15745},
      archivePrefix={arXiv},
      primaryClass={eess.IV},
      url={https://arxiv.org/abs/2506.15745}, 
}

@misc{yang2025streammemqueryagnostickvcache,
      title={StreamMem: Query-Agnostic KV Cache Memory for Streaming Video Understanding}, 
      author={Yanlai Yang and Zhuokai Zhao and Satya Narayan Shukla and Aashu Singh and Shlok Kumar Mishra and Lizhu Zhang and Mengye Ren},
      year={2025},
      eprint={2508.15717},
      archivePrefix={arXiv},
      primaryClass={cs.CV},
      url={https://arxiv.org/abs/2508.15717}, 
}

@misc{chen2026streamingtomstreamingtokencompression,
      title={StreamingTOM: Streaming Token Compression for Efficient Video Understanding}, 
      author={Xueyi Chen and Keda Tao and Kele Shao and Huan Wang},
      year={2026},
      eprint={2510.18269},
      archivePrefix={arXiv},
      primaryClass={cs.CV},
      url={https://arxiv.org/abs/2510.18269}, 
}

@misc{wang2026acceleratingstreamingvideolarge,
      title={Accelerating Streaming Video Large Language Models via Hierarchical Token Compression}, 
      author={Yiyu Wang and Xuyang Liu and Xiyan Gui and Xinying Lin and Boxue Yang and Chenfei Liao and Tailai Chen and Linfeng Zhang},
      year={2026},
      eprint={2512.00891},
      archivePrefix={arXiv},
      primaryClass={cs.CV},
      url={https://arxiv.org/abs/2512.00891}, 
}

@misc{chen2025streamkvstreamingvideoquestionanswering,
      title={StreamKV: Streaming Video Question-Answering with Segment-based KV Cache Retrieval and Compression}, 
      author={Yilong Chen and Xiang Bai and Zhibin Wang and Chengyu Bai and Yuhan Dai and Ming Lu and Shanghang Zhang},
      year={2025},
      eprint={2511.07278},
      archivePrefix={arXiv},
      primaryClass={cs.CV},
      url={https://arxiv.org/abs/2511.07278}, 
}

@misc{chen2024videollmonlineonlinevideolarge,
      title={VideoLLM-online: Online Video Large Language Model for Streaming Video}, 
      author={Joya Chen and Zhaoyang Lv and Shiwei Wu and Kevin Qinghong Lin and Chenan Song and Difei Gao and Jia-Wei Liu and Ziteng Gao and Dongxing Mao and Mike Zheng Shou},
      year={2024},
      eprint={2406.11816},
      archivePrefix={arXiv},
      primaryClass={cs.CV},
      url={https://arxiv.org/abs/2406.11816}, 
}

@misc{qian2025dispiderenablingvideollms,
      title={Dispider: Enabling Video LLMs with Active Real-Time Interaction via Disentangled Perception, Decision, and Reaction}, 
      author={Rui Qian and Shuangrui Ding and Xiaoyi Dong and Pan Zhang and Yuhang Zang and Yuhang Cao and Dahua Lin and Jiaqi Wang},
      year={2025},
      eprint={2501.03218},
      archivePrefix={arXiv},
      primaryClass={cs.CV},
      url={https://arxiv.org/abs/2501.03218}, 
}

@misc{yao2025timechatonline80visualtokens,
      title={TimeChat-Online: 80% Visual Tokens are Naturally Redundant in Streaming Videos}, 
      author={Linli Yao and Yicheng Li and Yuancheng Wei and Lei Li and Shuhuai Ren and Yuanxin Liu and Kun Ouyang and Lean Wang and Shicheng Li and Sida Li and Lingpeng Kong and Qi Liu and Yuanxing Zhang and Xu Sun},
      year={2025},
      eprint={2504.17343},
      archivePrefix={arXiv},
      primaryClass={cs.CV},
      url={https://arxiv.org/abs/2504.17343}, 
}

@misc{he2024malmmmemoryaugmentedlargemultimodal,
      title={MA-LMM: Memory-Augmented Large Multimodal Model for Long-Term Video Understanding}, 
      author={Bo He and Hengduo Li and Young Kyun Jang and Menglin Jia and Xuefei Cao and Ashish Shah and Abhinav Shrivastava and Ser-Nam Lim},
      year={2024},
      eprint={2404.05726},
      archivePrefix={arXiv},
      primaryClass={cs.CV},
      url={https://arxiv.org/abs/2404.05726}, 
}

@misc{tao2025dycokedynamiccompressiontokens,
      title={DyCoke: Dynamic Compression of Tokens for Fast Video Large Language Models}, 
      author={Keda Tao and Can Qin and Haoxuan You and Yang Sui and Huan Wang},
      year={2025},
      eprint={2411.15024},
      archivePrefix={arXiv},
      primaryClass={cs.CV},
      url={https://arxiv.org/abs/2411.15024}, 
}

@misc{shao2025holitomholistictokenmerging,
      title={HoliTom: Holistic Token Merging for Fast Video Large Language Models}, 
      author={Kele Shao and Keda Tao and Can Qin and Haoxuan You and Yang Sui and Huan Wang},
      year={2025},
      eprint={2505.21334},
      archivePrefix={arXiv},
      primaryClass={cs.CV},
      url={https://arxiv.org/abs/2505.21334}, 
}

@misc{huang2024prunevidvisualtokenpruning,
      title={PruneVid: Visual Token Pruning for Efficient Video Large Language Models}, 
      author={Xiaohu Huang and Hao Zhou and Kai Han},
      year={2024},
      eprint={2412.16117},
      archivePrefix={arXiv},
      primaryClass={cs.CV},
      url={https://arxiv.org/abs/2412.16117}, 
}

@misc{shen2025fastviddynamicdensitypruning,
      title={FastVID: Dynamic Density Pruning for Fast Video Large Language Models}, 
      author={Leqi Shen and Guoqiang Gong and Tao He and Yifeng Zhang and Pengzhang Liu and Sicheng Zhao and Guiguang Ding},
      year={2025},
      eprint={2503.11187},
      archivePrefix={arXiv},
      primaryClass={cs.CV},
      url={https://arxiv.org/abs/2503.11187}, 
}

@misc{xiao2026mukvmultigrainedkvcache,
      title={MuKV: Multi-Grained KV Cache Compression for Long Streaming Video Question-Answering}, 
      author={Junbin Xiao and Jiajun Chen and Tianxiang Sun and Xun Yang and Angela Yao},
      year={2026},
      eprint={2605.22269},
      archivePrefix={arXiv},
      primaryClass={cs.CV},
      url={https://arxiv.org/abs/2605.22269}, 
}

@misc{pang2026decouplecachekvcache,
      title={Decouple and Cache: KV Cache Construction for Streaming Video Understanding}, 
      author={Zhanzhong Pang and Dibyadip Chatterjee and Fadime Sener and Angela Yao},
      year={2026},
      eprint={2605.01858},
      archivePrefix={arXiv},
      primaryClass={cs.CV},
      url={https://arxiv.org/abs/2605.01858}, 
}

@misc{lee2026cachelocallyrecomputeselectively,
      title={Cache Locally, Recompute Selectively for Streaming Video Understanding}, 
      author={Junhyeok Lee and Sangyoon Lee and Jaeho Lee},
      year={2026},
      eprint={2610.29229},
      archivePrefix={arXiv},
      primaryClass={cs.CV},
      url={https://arxiv.org/abs/2610.29229}, 
}

@misc{xiao2024efficientstreaminglanguagemodels,
      title={Efficient Streaming Language Models with Attention Sinks}, 
      author={Guangxuan Xiao and Yuandong Tian and Beidi Chen and Song Han and Mike Lewis},
      year={2024},
      eprint={2309.17453},
      archivePrefix={arXiv},
      primaryClass={cs.CL},
      url={https://arxiv.org/abs/2309.17453}, 
}

@misc{li2025ovobenchfarvideollmsrealworld,
      title={OVO-Bench: How Far is Your Video-LLMs from Real-World Online Video Understanding?}, 
      author={Yifei Li and Junbo Niu and Ziyang Miao and Chunjiang Ge and Yuanhang Zhou and Qihao He and Xiaoyi Dong and Haodong Duan and Shuangrui Ding and Rui Qian and Pan Zhang and Yuhang Zang and Yuhang Cao and Conghui He and Jiaqi Wang},
      year={2025},
      eprint={2501.05510},
      archivePrefix={arXiv},
      primaryClass={cs.CV},
      url={https://arxiv.org/abs/2501.05510}, 
}

@misc{fu2025videommefirstevercomprehensiveevaluation,
      title={Video-MME: The First-Ever Comprehensive Evaluation Benchmark of Multi-modal LLMs in Video Analysis}, 
      author={Chaoyou Fu and Yuhan Dai and Yongdong Luo and Lei Li and Shuhuai Ren and Renrui Zhang and Zihan Wang and Chenyu Zhou and Yunhang Shen and Mengdan Zhang and Peixian Chen and Yanwei Li and Shaohui Lin and Sirui Zhao and Ke Li and Tong Xu and Xiawu Zheng and Enhong Chen and Caifeng Shan and Ran He and Xing Sun},
      year={2025},
      eprint={2405.21075},
      archivePrefix={arXiv},
      primaryClass={cs.CV},
      url={https://arxiv.org/abs/2405.21075}, 
}

@misc{mangalam2023egoschemadiagnosticbenchmarklongform,
      title={EgoSchema: A Diagnostic Benchmark for Very Long-form Video Language Understanding}, 
      author={Karttikeya Mangalam and Raiymbek Akshulakov and Jitendra Malik},
      year={2023},
      eprint={2308.09126},
      archivePrefix={arXiv},
      primaryClass={cs.CV},
      url={https://arxiv.org/abs/2308.09126}, 
}

@misc{wu2024longvideobenchbenchmarklongcontextinterleaved,
      title={LongVideoBench: A Benchmark for Long-context Interleaved Video-Language Understanding}, 
      author={Haoning Wu and Dongxu Li and Bei Chen and Junnan Li},
      year={2024},
      eprint={2407.15754},
      archivePrefix={arXiv},
      primaryClass={cs.CV},
      url={https://arxiv.org/abs/2407.15754}, 
}

@misc{li2024llavaonevisioneasyvisualtask,
      title={LLaVA-OneVision: Easy Visual Task Transfer}, 
      author={Bo Li and Yuanhan Zhang and Dong Guo and Renrui Zhang and Feng Li and Hao Zhang and Kaichen Zhang and Peiyuan Zhang and Yanwei Li and Ziwei Liu and Chunyuan Li},
      year={2024},
      eprint={2408.03326},
      archivePrefix={arXiv},
      primaryClass={cs.CV},
      url={https://arxiv.org/abs/2408.03326}, 
}

@InProceedings{pmlr-v235-liu24bz,
  title = 	 {{KIVI}: A Tuning-Free Asymmetric 2bit Quantization for {KV} Cache},
  author =       {Liu, Zirui and Yuan, Jiayi and Jin, Hongye and Zhong, Shaochen and Xu, Zhaozhuo and Braverman, Vladimir and Chen, Beidi and Hu, Xia},
  booktitle = 	 {Proceedings of the 41st International Conference on Machine Learning},
  pages = 	 {32332--32344},
  year = 	 {2024},
  editor = 	 {Salakhutdinov, Ruslan and Kolter, Zico and Heller, Katherine and Weller, Adrian and Oliver, Nuria and Scarlett, Jonathan and Berkenkamp, Felix},
  volume = 	 {235},
  series = 	 {Proceedings of Machine Learning Research},
  month = 	 {21--27 Jul},
  publisher =    {PMLR},
  url = 	 {https://proceedings.mlr.press/v235/liu24bz.html}
}

@misc{lin2024streamingbenchassessinggapmllms,
      title={StreamingBench: Assessing the Gap for MLLMs to Achieve Streaming Video Understanding}, 
      author={Junming Lin and Zheng Fang and Chi Chen and Zihao Wan and Fuwen Luo and Peng Li and Yang Liu and Maosong Sun},
      year={2024},
      eprint={2411.03628},
      archivePrefix={arXiv},
      primaryClass={cs.CV},
      url={https://arxiv.org/abs/2411.03628}, 
}

@misc{huang2025onlinevideounderstandingovbench,
      title={Online Video Understanding: OVBench and VideoChat-Online}, 
      author={Zhenpeng Huang and Xinhao Li and Jiaqi Li and Jing Wang and Xiangyu Zeng and Cheng Liang and Tao Wu and Xi Chen and Liang Li and Limin Wang},
      year={2025},
      eprint={2501.00584},
      archivePrefix={arXiv},
      primaryClass={cs.CV},
      url={https://arxiv.org/abs/2501.00584}, 
}

@misc{yang2025svbenchbenchmarktemporalmultiturn,
      title={SVBench: A Benchmark with Temporal Multi-Turn Dialogues for Streaming Video Understanding}, 
      author={Zhenyu Yang and Yuhang Hu and Zemin Du and Dizhan Xue and Shengsheng Qian and Jiahong Wu and Fan Yang and Weiming Dong and Changsheng Xu},
      year={2025},
      eprint={2502.10810},
      archivePrefix={arXiv},
      primaryClass={cs.CV},
      url={https://arxiv.org/abs/2502.10810}, 
}

@misc{xun2026rtvbenchbenchmarkingmllmcontinuous,
      title={RTV-Bench: Benchmarking MLLM Continuous Perception, Understanding and Reasoning through Real-Time Video}, 
      author={Shuhang Xun and Sicheng Tao and Jungang Li and Yibo Shi and Zhixin Lin and Zhanhui Zhu and Yibo Yan and Hanqian Li and Linghao Zhang and Shikang Wang and Yixin Liu and Hanbo Zhang and Ying Ma and Xuming Hu},
      year={2026},
      eprint={2505.02064},
      archivePrefix={arXiv},
      primaryClass={cs.CV},
      url={https://arxiv.org/abs/2505.02064}, 
}

@misc{lin2025ostbenchevaluatingcapabilitiesmllms,
      title={OST-Bench: Evaluating the Capabilities of MLLMs in Online Spatio-temporal Scene Understanding}, 
      author={Jingli Lin and Chenming Zhu and Runsen Xu and Xiaohan Mao and Xihui Liu and Tai Wang and Jiangmiao Pang},
      year={2025},
      eprint={2507.07984},
      archivePrefix={arXiv},
      primaryClass={cs.CV},
      url={https://arxiv.org/abs/2507.07984}, 
}

@misc{wang2025streambridgeturningofflinevideo,
      title={StreamBridge: Turning Your Offline Video Large Language Model into a Proactive Streaming Assistant}, 
      author={Haibo Wang and Bo Feng and Zhengfeng Lai and Mingze Xu and Shiyu Li and Weifeng Ge and Afshin Dehghan and Meng Cao and Ping Huang},
      year={2025},
      eprint={2505.05467},
      archivePrefix={arXiv},
      primaryClass={cs.CV},
      url={https://arxiv.org/abs/2505.05467}, 
}

@misc{wang2026thinkwatchingonlinestreaming,
      title={Think While Watching: Online Streaming Segment-Level Memory for Multi-Turn Video Reasoning in Multimodal Large Language Models}, 
      author={Lu Wang and Zhuoran Jin and Yupu Hao and Yubo Chen and Kang Liu and Yulong Ao and Jun Zhao},
      year={2026},
      eprint={2603.11896},
      archivePrefix={arXiv},
      primaryClass={cs.CV},
      url={https://arxiv.org/abs/2603.11896}, 
}

@misc{zeng2026onestreamerunifyingperceptionmemory,
      title={OneStreamer: Unifying Perception, Memory, and Proactive Response in Streaming Video Interaction}, 
      author={Xiangyu Zeng and Yuandong Yang and Zhiqiu Zhang and Yuhan Zhu and Xinhao Li and Qingyi Si and Dingyu Yao and Changlian Ma and Haoran Chen and Xinyu Chen and Yansong Shi and Junhao Zhou and Yifei Li and Jun Zhang and Chuanyu Qin and Chenxu Yang and Xinlei Yu and Kun Ouyang and Yuchen Shao and Qianshan Wei and Changhai Zhou and Jun Gao and Jiaqi Wang and Limin Wang},
      year={2026},
      eprint={2610.01762},
      archivePrefix={arXiv},
      primaryClass={cs.CV},
      url={https://arxiv.org/abs/2610.01762}, 
}

@misc{qian2024streaminglongvideounderstanding,
      title={Streaming Long Video Understanding with Large Language Models}, 
      author={Rui Qian and Xiaoyi Dong and Pan Zhang and Yuhang Zang and Shuangrui Ding and Dahua Lin and Jiaqi Wang},
      year={2024},
      eprint={2405.16009},
      archivePrefix={arXiv},
      primaryClass={cs.CV},
      url={https://arxiv.org/abs/2405.16009}, 
}

@misc{wang2025videollamblongstreamingvideo,
      title={VideoLLaMB: Long Streaming Video Understanding with Recurrent Memory Bridges}, 
      author={Yuxuan Wang and Yiqi Song and Cihang Xie and Yang Liu and Zilong Zheng},
      year={2025},
      eprint={2409.01071},
      archivePrefix={arXiv},
      primaryClass={cs.CV},
      url={https://arxiv.org/abs/2409.01071}, 
}

@misc{chatterjee2025memoryefficientstreamingvideollmsrealtime,
      title={Memory-efficient Streaming VideoLLMs for Real-time Procedural Video Understanding}, 
      author={Dibyadip Chatterjee and Edoardo Remelli and Yale Song and Bugra Tekin and Abhay Mittal and Bharat Bhatnagar and Necati Cihan Camgöz and Shreyas Hampali and Eric Sauser and Shugao Ma and Angela Yao and Fadime Sener},
      year={2025},
      eprint={2504.13915},
      archivePrefix={arXiv},
      primaryClass={cs.CV},
      url={https://arxiv.org/abs/2504.13915}, 
}

@misc{xie2026fluxmemadaptivehierarchicalmemory,
      title={FluxMem: Adaptive Hierarchical Memory for Streaming Video Understanding}, 
      author={Yiweng Xie and Bo He and Junke Wang and Xiangyu Zheng and Ziyi Ye and Zuxuan Wu},
      year={2026},
      eprint={2603.02096},
      archivePrefix={arXiv},
      primaryClass={cs.CV},
      url={https://arxiv.org/abs/2603.02096}, 
}

@misc{wen2026eventmemagenthierarchicaleventcentricmemory,
      title={EventMemAgent: Hierarchical Event-Centric Memory for Online Video Understanding with Adaptive Tool Use}, 
      author={Siwei Wen and Zhangcheng Wang and Xingjian Zhang and Lei Huang and Wenjun Wu},
      year={2026},
      eprint={2602.15329},
      archivePrefix={arXiv},
      primaryClass={cs.CV},
      url={https://arxiv.org/abs/2602.15329}, 
}

@misc{fu2026streamflowdynamicmemoryflows,
      title={StreamFlow: Dynamic Memory Flows for Streaming Video Understanding}, 
      author={Muxin Fu and Yifan Zhang and Wentao Zhang and Fangming Guo and Qian Chen and Guibin Zhang and Shuicheng Yan and Bo An},
      year={2026},
      eprint={2608.10949},
      archivePrefix={arXiv},
      primaryClass={cs.CV},
      url={https://arxiv.org/abs/2608.10949}, 
}

@misc{li2025videoscanenablingefficientstreaming,
      title={VideoScan: Enabling Efficient Streaming Video Understanding via Frame-level Semantic Carriers}, 
      author={Ruanjun Li and Yuedong Tan and Yuanming Shi and Jiawei Shao},
      year={2025},
      eprint={2503.09387},
      archivePrefix={arXiv},
      primaryClass={cs.CV},
      url={https://arxiv.org/abs/2503.09387}, 
}

@misc{xu2026streamingvlmrealtimeunderstandinginfinite,
      title={StreamingVLM: Real-Time Understanding for Infinite Video Streams}, 
      author={Ruyi Xu and Guangxuan Xiao and Yukang Chen and Liuning He and Yao Lu and Song Han},
      year={2026},
      eprint={2510.09608},
      archivePrefix={arXiv},
      primaryClass={cs.CV},
      url={https://arxiv.org/abs/2510.09608}, 
}

@misc{patel2025cacheflowcompressivestreamingmemory,
      title={CacheFlow: Compressive Streaming Memory for Efficient Long-Form Video Understanding}, 
      author={Shrenik Patel and Daivik Patel},
      year={2025},
      eprint={2511.13644},
      archivePrefix={arXiv},
      primaryClass={cs.CV},
      url={https://arxiv.org/abs/2511.13644}, 
}

@misc{kim2025vrexrealtimestreamingvideo,
      title={V-Rex: Real-Time Streaming Video LLM Acceleration via Dynamic KV Cache Retrieval}, 
      author={Donghyuk Kim and Sejeong Yang and Wonjin Shin and Joo-Young Kim},
      year={2025},
      eprint={2512.12284},
      archivePrefix={arXiv},
      primaryClass={eess.IV},
      url={https://arxiv.org/abs/2512.12284}, 
}

@misc{wan2025medadynamickvcache,
      title={MEDA: Dynamic KV Cache Allocation for Efficient Multimodal Long-Context Inference}, 
      author={Zhongwei Wan and Hui Shen and Xin Wang and Che Liu and Zheda Mai and Mi Zhang},
      year={2025},
      eprint={2502.17599},
      archivePrefix={arXiv},
      primaryClass={cs.CL},
      url={https://arxiv.org/abs/2502.17599}, 
}

@misc{jin2025streamingassistantefficientvisualtoken,
      title={StreamingAssistant: Efficient Visual Token Pruning for Accelerating Online Video Understanding}, 
      author={Xinqi Jin and Hanxun Yu and Bohan Yu and Kebin Liu and Jian Liu and Keda Tao and Yixuan Pei and Huan Wang and Fan Dang and Jiangchuan Liu and Weiqiang Wang},
      year={2025},
      eprint={2512.12560},
      archivePrefix={arXiv},
      primaryClass={cs.CV},
      url={https://arxiv.org/abs/2512.12560}, 
}

@misc{wu2024videollmmodefficientvideolanguagestreaming,
      title={VideoLLM-MoD: Efficient Video-Language Streaming with Mixture-of-Depths Vision Computation}, 
      author={Shiwei Wu and Joya Chen and Kevin Qinghong Lin and Qimeng Wang and Yan Gao and Qianli Xu and Tong Xu and Yao Hu and Enhong Chen and Mike Zheng Shou},
      year={2024},
      eprint={2408.16730},
      archivePrefix={arXiv},
      primaryClass={cs.CV},
      url={https://arxiv.org/abs/2408.16730}, 
}

@misc{zhang2026weavetimestreamearlierframes,
      title={WeaveTime: Stream from Earlier Frames into Emergent Memory in VideoLLMs}, 
      author={Yulin Zhang and Cheng Shi and Sibei Yang},
      year={2026},
      eprint={2602.22142},
      archivePrefix={arXiv},
      primaryClass={cs.CV},
      url={https://arxiv.org/abs/2602.22142}, 
}

@misc{zhang2026thinkasyouseestreamingchainofthoughtreasoning,
      title={Think-as-You-See: Streaming Chain-of-Thought Reasoning for Large Vision-Language Models}, 
      author={Jialiang Zhang and Junlong Tong and Junyan Lin and Hao Wu and Yirong Sun and Yunpu Ma and Xiaoyu Shen},
      year={2026},
      eprint={2603.02872},
      archivePrefix={arXiv},
      primaryClass={cs.CV},
      url={https://arxiv.org/abs/2603.02872}, 
}
}

\end{document}